\documentclass[11pt]{article}

\PassOptionsToPackage{table}{xcolor}
\usepackage{acl}   % public/arXiv version

\usepackage[T1]{fontenc}
\usepackage[utf8]{inputenc}
\usepackage{times}
\usepackage{latexsym}
\usepackage{amsmath}
\usepackage{amssymb}
\usepackage{graphicx}
\usepackage{booktabs}
\usepackage{multirow}
\usepackage{array}
\usepackage{microtype}
\usepackage{pgfplots}
\pgfplotsset{compat=1.18}
\usepackage{tikz}

\definecolor{robust}{HTML}{D4EDDA}
\definecolor{degraded}{HTML}{F8D7DA}
\definecolor{neutral}{HTML}{FFF3CD}

\title{\textbf{Not All Linguistic Capabilities Degrade Equally Under Quantization}}

\author{Arunabh Majumdar \\
  \textit{Independent Researcher}}

\date{}

\begin{document}

\maketitle

\begin{abstract}
Low-precision quantization enables efficient LLM deployment, but its effect on distinct
linguistic capabilities is poorly characterised: prior evaluations report aggregate metrics
(perplexity, task accuracy), obscuring differential degradation. We evaluate four
instruction-tuned models (Qwen 2.5-7B, Mistral 7B, Llama 3.1-8B, Gemma-2-9B) across four
NLG tasks (summarisation, dialogue, data-to-text, simplification) and five quantization
conditions (4-bit AWQ/GPTQ/GGUF, 2-bit GGUF, 16-bit baseline), measuring lexical accuracy
(ROUGE), syntactic well-formedness (grammar error rate), factual consistency (AlignScore),
and discourse/instruction-following (GPT-4o-mini judge). Across 92 conditions ($\approx$500
samples each): (1)~Friedman tests reject uniform degradation in \textbf{84\%} of
model-task-bit-width combinations ($p < 0.05$); (2)~factual consistency is more stable than
grammar at 4-bit across all architectures (AlignScore mean change: $-1.8\%$, $d = -0.355$;
grammar degrades more in 18/27 cells, Bonferroni-corrected); (3)~grammar direction is
\emph{architecture-dependent}: Qwen degrades ($+19.0\%$) while Llama improves ($-12.8\%$); (4)~grammar improvement on dialogue (3/4 models) is not a length artefact:
per-sample length--grammar correlations are near zero, and Mistral falsifies the length
hypothesis (output $+34.4\%$ longer, grammar rate $-37.9\%$). Compression does not yield a
single robustness profile; it induces capability-specific changes depending on architecture,
task, and quantization method.
\end{abstract}

%% ==========================================================================
\section{Introduction}
%% ==========================================================================

Quantization --- reducing the numerical precision of model weights from 16-bit to 8-bit,
4-bit, or lower --- has become the primary mechanism for deploying large language models
under memory and throughput constraints \citep{frantar2022gptq,lin2023awq,dettmers2022llm}.
Production deployments routinely use 4-bit quantized models without systematic understanding
of which linguistic capabilities are preserved and which are not.

The dominant evaluation paradigm answers this question at the level of aggregate benchmarks:
perplexity, question-answering accuracy, or overall summarisation quality scores.
These measures conflate distinct linguistic capabilities into a single number.
A model whose factual accuracy holds steady while syntactic well-formedness collapses
will appear to ``pass'' a ROUGE-based evaluation, yet fail qualitatively in ways that
matter for downstream use.

We ask a more fine-grained question: \textbf{does quantization degrade different linguistic
capabilities at different rates, and is this pattern consistent across model architectures
and NLG tasks?} The null hypothesis --- that all capabilities degrade uniformly as
bit-width decreases --- is the implicit assumption behind aggregate evaluations. We test it
directly.

Our study covers four models from distinct architectural families, four NLG tasks that
isolate different primary capability dimensions, and five quantization conditions spanning
the range from 8-bit to 2-bit precision, using three quantization methods (AWQ, GPTQ,
GGUF). Across 92 experimental conditions ($\approx 500$ samples each), our results indicate:

\begin{enumerate}
\item Friedman tests reject uniform degradation in \textbf{84\%} of conditions (27/32,
      $p < 0.05$); post-hoc Wilcoxon confirms grammar degrades significantly more than
      factual consistency in 18/27 cells after Bonferroni correction.
\item Factual consistency (AlignScore) is substantially more stable than grammar at 4-bit
      across all four architectures ($d = -0.355$, mean $= -1.8\%$; no model crosses the
      10\% degradation threshold).
\item Grammar direction is \emph{architecture-dependent}: Qwen degrades ($+19.0\%$, $d$
      up to $+0.320$) while Llama improves ($-12.8\%$), with the largest differential
      on Llama dialogue: grammar $d = -1.142$ vs AlignScore $d = -0.131$ at 4-bit AWQ.
\item Grammar improvement on dialogue (3/4 models) is not a length artefact: per-sample
      length--grammar correlations are near zero; Mistral output gets longer ($+34.4\%$)
      while grammar rate \emph{decreases} ($-37.9\%$).
\end{enumerate}

Within the four models and settings evaluated here, compression does not produce a single
robustness profile; it induces capability-specific changes whose magnitude and direction
depend on the interaction between architecture, task, and quantization method.

%% ==========================================================================
\section{Related Work}
\label{sec:related}
%% ==========================================================================

Early quantization papers \citep{frantar2022gptq,lin2023awq,dettmers2022llm,gerganov2023gguf}
reported quality via perplexity and zero-shot benchmarks --- single aggregate numbers that
do not decompose change into distinct linguistic capability dimensions. Later work
broadened scope but stayed orthogonal to NLG quality: \citet{xu2024beyond} examined
safety and bias axes; \citet{jin2024comprehensive} evaluated knowledge and alignment at
task level; \citet{emnlp2025truthfulness} studied three truthfulness sub-dimensions within
a single capability domain.

Two recent papers conduct single-capability deep dives that complement our multi-dimensional
approach: \citet{quantreasoning2025} find mathematical reasoning disproportionately sensitive
to quantization, while \citet{longcontext2025} show quantization effects on long-context
tasks. Neither compares the target capability against others, making it impossible to assess
whether the observed sensitivity is \emph{selective} or simply reflects global degradation.

Our capability framework builds on \citet{gatt2018survey}'s survey of NLG quality
dimensions and \citet{celikyilmaz2020evaluation}'s evaluation taxonomy, using AlignScore
\citep{zha2023alignscore} for factual consistency and LanguageTool grammar error rate
\citep{naber2003languagetool} normalised per 100 tokens for syntactic well-formedness.
No prior work applies a structured, multi-dimensional NLG capability framework to
characterise \emph{differential} degradation across bit-widths, or identifies
capability-specific precision thresholds, or reports per-capability effect sizes that
allow the \emph{magnitude} of differential degradation to be assessed.

%% ==========================================================================
\section{Capability Framework}
\label{sec:framework}
%% ==========================================================================

We evaluate six capability dimensions:

\begin{itemize}
\item \textbf{Lexical accuracy} (ROUGE-1, ROUGE-L): reference overlap measuring whether
      the model reproduces key content words from the reference output.
      Standard proxy for surface-level accuracy in summarisation and data-to-text tasks.
\item \textbf{Syntactic well-formedness} (grammar error rate): grammatical error count per
      100 tokens, measured with LanguageTool \citep{naber2003languagetool}. Operationalises
      surface-level fluency and morpho-syntactic correctness.
\item \textbf{Factual consistency} (AlignScore): NLI-based entailment score of the
      generated output with respect to the source document \citep{zha2023alignscore}.
      Operationalises whether the model preserves source-grounded factual claims.
\item \textbf{Discourse coherence} (GPT-4o-mini judge, 1--5): logical structure and
      ease of following, rated by GPT-4o-mini from incoherent (1) to fully coherent (5).
\item \textbf{Instruction-following quality} (GPT-4o-mini judge, 1--5): degree to which
      the output follows the task instruction with clear reasoning, rated from
      non-compliant (1) to fully compliant (5).
\end{itemize}

\paragraph{Limitations of operationalisation.}
ROUGE measures lexical overlap, not semantic accuracy. Grammar error rate reflects
LanguageTool's rule coverage, which differs by register and genre. AlignScore uses an NLI
proxy trained on academic and news text; it may under-report factual errors in dialogue.
LLM-as-judge scores are subject to model bias and may conflate fluency with quality.
We report these metrics as operationalisations, not as direct capability measurements.

%% ==========================================================================
\section{Experimental Setup}
\label{sec:setup}
%% ==========================================================================

\subsection{Models}

We evaluate four instruction-tuned models from distinct architectural families:

\begin{table}[t]
\centering
\small
\begin{tabular}{llll}
\toprule
\textbf{Model} & \textbf{Size} & \textbf{Family} & \textbf{Cond.} \\
\midrule
Qwen 2.5-7B Instruct & 7B & Qwen & 7 \\
Mistral 7B Instruct v0.3 & 7B & Mistral & 6 \\
Llama 3.1-8B Instruct & 8B & Llama & 5 \\
Gemma-2-9B Instruct & 9B & Gemma & 5 \\
\bottomrule
\end{tabular}
\caption{Models and condition counts. See \S\ref{sec:conditions} for exclusions.}
\label{tab:models}
\end{table}

\subsection{Quantization Conditions}
\label{sec:conditions}

Each model is evaluated at 16-bit (baseline) and at reduced precision using three methods:

\begin{itemize}
\item \textbf{AWQ} \citep{lin2023awq}: 4-bit and 8-bit.
      All AWQ models loaded via HuggingFace Transformers' native AWQ path
      (AwqMarlinLinear kernel), avoiding the AutoAWQ \texttt{awq\_ext} extension
      which has an undefined symbol in the CUDA 12.8 environment used.
\item \textbf{GPTQ} \citep{frantar2022gptq}: 4-bit and 8-bit (where Hub weights exist).
\item \textbf{GGUF} \citep{gerganov2023gguf}: 4-bit and 2-bit (via llama.cpp-compatible
      loading through HuggingFace \texttt{llama-cpp-python}).
\end{itemize}

AWQ-8 is included only for Qwen (exploratory); it incurs a 7$\times$ throughput penalty via
BitsAndBytes INT8 and was excluded from Mistral, Llama, and Gemma to manage GPU cost.
GPTQ-8 is excluded for Llama and Gemma (no Hub weights available).
The resulting matrix spans 23 model$\times$condition pairs collapsed into 92 conditions
across 4 tasks ($\approx 500$ samples each).

\subsection{Tasks and Datasets}

Four NLG tasks are selected to isolate distinct primary capability dimensions:

\begin{table}[t]
\centering
\resizebox{\columnwidth}{!}{%
\begin{tabular}{llrl}
\toprule
\textbf{Task} & \textbf{Dataset} & \textbf{$n$} & \textbf{Primary dimension} \\
\midrule
Summarisation & CNN/DM \citep{see2017get} & 500 & Factual consistency \\
Dialogue & PersonaChat \citep{zhang2018personalizing} & 500 & Discourse coherence \\
Data-to-text & WebNLG 2020 \citep{gardent2017webnlg} & 500 & Lexical accuracy \\
Simplification & TurkCorpus \citep{xu2016optimizing} & 359$^{\dagger}$ & Syntactic fluency \\
\bottomrule
\end{tabular}%
}
\caption{Tasks and datasets. $^{\dagger}$After deduplication.}
\label{tab:tasks}
\end{table}

\paragraph{Dataset notes.}
DailyDialog was replaced by PersonaChat (multi-turn human dialogue) due to a loading-script
incompatibility with \texttt{datasets}$\geq$2.20; both target the same discourse coherence
dimension. WebNLG and TurkCorpus were loaded via direct GCS/GitHub downloads, bypassing
the \texttt{datasets}$\geq$3.0 loading-script restriction.

\subsection{Generation Protocol}

All generations use greedy decoding (temperature $= 0$) with \texttt{torch.manual\_seed(42)}.
Only bit-width and quantization method vary across conditions; prompts, datasets, and
generation parameters are held constant. Each generation file is produced once and reused
across scoring passes. The Mistral TurkCorpus 16-bit condition produced anomalously low
ROUGE-1 scores (0.28 vs 0.56--0.63 for compressed variants), consistent with an
instruction-following formatting failure at full precision. This condition is retained in the
dataset but flagged; its effect on pooled statistics is noted where relevant.

\subsection{Statistical Analysis}

\paragraph{Degradation metric.}
For each condition, we compute a normalised degradation score per capability $c$ at
bit-width $b$:
\[
\delta(c, b) = \frac{\text{score}_{16}(c) - \text{score}_{b}(c)}{\text{score}_{16}(c)}
\]
For grammar error rate (lower is better), the numerator is reversed so that positive
$\delta$ always denotes quality loss.

\paragraph{H$_0$ test.}
For each model$\times$task$\times$bit-width combination, we apply a Friedman test
\citep{friedman1937} across the $k=6$ capability degradation scores to test whether their
ranks are drawn from a uniform distribution (H$_0$: all capabilities degrade equally).
The 32 tests are treated as exploratory per-cell hypothesis tests --- each evaluates
whether degradation is uniform within one specific (model, task, bit-width) combination
--- rather than as a single family-wise claim, and no additional correction is applied
across cells. Family-wise correction is applied within each cell in the post-hoc
Wilcoxon step (Section~\ref{sec:posthoc}).

\paragraph{Effect sizes.}
Cohen's $d$ is computed from raw score distributions (baseline vs compressed), pooled
across model$\times$task combinations at each bit-width. We report effect sizes at the
raw-score level rather than the per-sample ratio level to avoid sensitivity to small
baseline values in the denominator. Bootstrap 95\% confidence intervals ($n=1000$) are
reported for pooled means.

\paragraph{Post-hoc tests.}
For cells where Friedman rejects $H_0$, we apply pairwise Wilcoxon signed-rank tests
between grammar and AlignScore degradation arrays, with Bonferroni correction for three
comparisons per cell.

\paragraph{Regression.}
We fit an OLS regression with HC3 heteroscedasticity-robust standard errors:
\begin{align*}
\delta \sim{} &\log_2(\text{bw}) + \text{Arch} + \text{Task} + \text{Cap} \\
              &+ \log_2(\text{bw}) \times \text{Cap} + \varepsilon
\end{align*}
The $\log_2(\text{bw}) \times \text{Capability}$ interaction is the primary test for
whether capability-specific degradation rates depend on bit-width.

%% ==========================================================================
\section{Results}
\label{sec:results}
%% ==========================================================================

\subsection{Primary: Rejection of Uniform Degradation}
\label{sec:friedman}

Table~\ref{tab:friedman} reports Friedman test outcomes for all 32 model$\times$task$\times$
bit-width combinations. \textbf{27 of 32 (84\%) reject $H_0$ at $p < 0.05$}, indicating
that quantization does not uniformly degrade all capabilities in the large majority of
experimental conditions.

\begin{table}[t]
\centering
\resizebox{\columnwidth}{!}{%
\begin{tabular}{llrcrc}
\toprule
\multirow{2}{*}{\textbf{Model}} & \multirow{2}{*}{\textbf{Task}}
  & \multicolumn{2}{c}{\textbf{4-bit}} & & \textbf{2-bit} \\
\cmidrule{3-4}
& & $\chi^2$ & sig & & sig \\
\midrule
\multirow{4}{*}{Qwen 2.5-7B}
  & Summarisation &  87.28 & *** & & *** \\
  & Dialogue      & 102.65 & *** & & *** \\
  & WebNLG        & 171.98 & *** & & *** \\
  & TurkCorpus    & 338.64 & *** & & ns  \\
\midrule
\multirow{4}{*}{Mistral 7B}
  & Summarisation &  38.97 & *** & & ns  \\
  & Dialogue      &  57.07 & *** & & *** \\
  & WebNLG        & 453.26 & *** & & *** \\
  & TurkCorpus    & 416.77 & *** & & *** \\
\midrule
\multirow{4}{*}{Llama 3.1-8B}
  & Summarisation &  25.35 & *** & & *** \\
  & Dialogue      & 298.61 & *** & & *** \\
  & WebNLG        &  18.37 & **  & & *** \\
  & TurkCorpus    &  30.67 & *** & & *** \\
\midrule
\multirow{4}{*}{Gemma-2-9B}
  & Summarisation &   7.37 & ns  & & ns  \\
  & Dialogue      &  26.21 & *** & & *   \\
  & WebNLG        &  21.15 & *** & & *** \\
  & TurkCorpus    &   3.78 & ns  & & *** \\
\midrule
\multicolumn{2}{l}{\textbf{Sig.\ ($p{<}0.05$)}} & & \textbf{14/16} & & \textbf{13/16} \\
\bottomrule
\end{tabular}%
}
\caption{Friedman test ($H_0$: uniform degradation; $df=5$, six capabilities). $\chi^2$ reported for
4-bit (primary); 2-bit significance coded only.
*** $p{<}0.001$, ** $p{<}0.01$, * $p{<}0.05$, ns.}
\label{tab:friedman}
\end{table}

The five non-significant cases (Qwen TurkCorpus 2-bit; Gemma Summarisation 4-bit and
2-bit; Gemma TurkCorpus 4-bit; Mistral Summarisation 2-bit) are not counterexamples
to the thesis: they represent conditions where overall degradation is small enough
that differences across capability dimensions cannot be resolved at the available
sample sizes ($n = 53$--$441$).

\subsection{Post-Hoc: Grammar vs Factual Consistency}
\label{sec:posthoc}

Among the 27 Friedman-significant cells, we apply pairwise Wilcoxon signed-rank tests
comparing grammar and AlignScore degradation arrays (Bonferroni correction: $n_{\text{comparisons}} = 3$).
\textbf{18 of 27 cells show significantly greater grammar degradation than factual
degradation after correction} ($p_{\text{Bonf}} < 0.05$). The 9 non-significant cells
are concentrated in Llama (where grammar \emph{improves}) and Gemma (where
grammar effects are near zero).

\subsection{Factual Consistency: Substantially More Stable Than Grammar}
\label{sec:factual}

Table~\ref{tab:alignscore} presents AlignScore changes at 4-bit AWQ relative to 16-bit
baseline across all model$\times$task combinations. The dominant pattern is
near-zero or negative degradation (i.e., factual consistency is stable or
improves under compression).

\begin{table}[t]
\centering
\resizebox{\columnwidth}{!}{%
\begin{tabular}{lrrrrr}
\toprule
\textbf{Model} & \textbf{Summ} & \textbf{Dial} & \textbf{Web} & \textbf{Turk} & \textbf{Mean} \\
\midrule
Qwen 2.5-7B   & $+0.2\%$ & $\mathbf{-22.5\%}$ & $+0.3\%$ & $+1.4\%$ & $-5.2\%$ \\
Mistral 7B    & $+2.2\%$ & $-3.7\%$ & $+1.3\%$ & $-0.5\%$ & $-0.2\%$ \\
Llama 3.1-8B  & $-0.4\%$ & $-11.1\%$ & $+0.0\%$ & $+3.4\%$ & $-2.0\%$ \\
Gemma-2-9B    & $+0.5\%$ & $+6.3\%$ & $+0.4\%$ & $+0.7\%$ & $+2.0\%$ \\
\midrule
\textbf{Mean} & $+0.6\%$ & $-7.7\%$ & $+0.5\%$ & $+1.2\%$ & $\mathbf{-1.4\%}$ \\
\bottomrule
\end{tabular}%
}
\caption{AlignScore change at 4-bit AWQ vs 16-bit. Positive = degraded (lower AlignScore);
negative = improved. Overall mean $= -1.4\%$; largest improvement $= -22.5\%$ (Qwen dialogue);
largest degradation $= +6.3\%$ (Gemma dialogue).}
\label{tab:alignscore}
\end{table}

Pooled across all models and tasks at 4-bit, the AlignScore Cohen's $d = -0.355$
(95\% CI: $[-4.2\%, +0.1\%]$ for mean degradation). The near-zero upper bound on the
confidence interval is consistent with the absence of meaningful factual degradation at
4-bit, within the four models evaluated.

The largest single deviation is Qwen dialogue ($-22.5\%$, an improvement): compressed
variants score substantially higher on entailment than the 16-bit baseline on PersonaChat.
Llama dialogue shows the same direction ($-11.1\%$). Both are consistent with 4-bit AWQ
producing more conservative, source-hugging responses on the dialogue task; absolute
AlignScore values remain within $0.02$--$0.09$ points on the $[0,1]$ scale.
The only cell with notable degradation is Gemma dialogue ($+6.3\%$), which is
still small relative to grammar effects in the same conditions.

\subsection{Grammar Error Rate: Architecture-Dependent}
\label{sec:grammar}

Table~\ref{tab:grammar} presents grammar error rate changes at 4-bit AWQ. The pattern
differs strikingly from factual consistency: the direction of change is architecture-dependent.

\begin{table}[t]
\centering
\resizebox{\columnwidth}{!}{%
\begin{tabular}{lrrrrr}
\toprule
\textbf{Model} & \textbf{Summ} & \textbf{Dial} & \textbf{Web} & \textbf{Turk} & \textbf{Mean} \\
\midrule
Qwen 2.5-7B   & $+18.8\%$ & $+58.5\%$ & $+28.0\%$ & $+52.8\%$ & $\cellcolor{degraded}+19.0\%$ \\
Mistral 7B    & $+40.5\%$ & $-37.9\%$ & $-12.5\%$ & $-9.3\%$  & $\cellcolor{neutral}{\approx}0.0\%$ \\
Llama 3.1-8B  & $-6.3\%$  & $-62.7\%$ & $-7.5\%$  & $-4.2\%$  & $\cellcolor{robust}-12.8\%$ \\
Gemma-2-9B    & $+0.4\%$  & $-28.6\%$ & $+5.9\%$  & $-5.2\%$  & $\cellcolor{robust}-2.6\%$ \\
\midrule
\textbf{Pooled} & & & & & $\approx +0.9\%$ \\
\bottomrule
\end{tabular}%
}
\caption{Grammar error rate change at 4-bit AWQ vs 16-bit. Positive = more errors.
Pooled mean $\approx 0$ because Qwen degrades and Llama improves.
\colorbox{degraded}{red}: degrades; \colorbox{neutral}{yellow}: flat;
\colorbox{robust}{green}: improves.}
\label{tab:grammar}
\end{table}

The pooled Cohen's $d = +0.049$ (95\% CI: $[-6.4\%, +8.0\%]$) is near zero and spans zero.
This pooled statistic is not informative on its own: Qwen 2.5-7B shows a mean grammar
degradation of $+19.0\%$, while Llama 3.1-8B shows a mean improvement of $-12.8\%$.
These opposing effects cancel in the pool. The grammar result must be read per-architecture.

The dialogue task shows the most dramatic pattern: grammar \emph{improves} for 3 of 4 models
at 4-bit (Mistral: $-37.9\%$, Llama: $-62.7\%$, Gemma: $-28.6\%$), while Qwen degrades
($+58.5\%$). Section~\ref{sec:grammar_reversal} investigates this in depth.

\subsection{Per-Model Effect Sizes: Grammar vs Factual Consistency}
\label{sec:effectsizes}

Table~\ref{tab:cohens_d} reports Cohen's $d$ at 4-bit AWQ for grammar and AlignScore
per model$\times$task, computed from raw score distributions. Positive $d$ indicates
degradation (compressed model worse); negative $d$ indicates improvement.
This table provides the magnitude information that pooled statistics obscure.

\begin{table}[t]
\centering
\resizebox{\columnwidth}{!}{%
\begin{tabular}{llrrr}
\toprule
\textbf{Model} & \textbf{Task} & \textbf{Gram $d$} & \textbf{Align $d$} & \textbf{R-1 $d$} \\
\midrule
\multirow{4}{*}{Qwen 2.5-7B}
  & Summarisation & $+0.173$ & $+0.005$ & $+0.486$ \\
  & Dialogue      & $+0.230$ & $-0.283$ & $+0.622$ \\
  & WebNLG        & $+0.224$ & $+0.019$ & $+0.438$ \\
  & TurkCorpus    & $+0.320$ & $+0.174$ & $+2.730$ \\
\midrule
\multirow{4}{*}{Mistral 7B}
  & Summarisation & $+0.167$ & $+0.061$ & $+0.328$ \\
  & Dialogue      & $-0.118$ & $-0.040$ & $+0.141$ \\
  & WebNLG        & $-0.116$ & $+0.109$ & $+0.651$ \\
  & TurkCorpus    & $-0.080$ & $-0.041$ & $-1.540$ \\
\midrule
\multirow{4}{*}{Llama 3.1-8B}
  & Summarisation & $-0.064$ & $-0.011$ & $+0.044$ \\
  & Dialogue      & $\mathbf{-1.142}$ & $-0.131$ & $-0.045$ \\
  & WebNLG        & $-0.073$ & $+0.002$ & $+0.005$ \\
  & TurkCorpus    & $-0.050$ & $+0.129$ & $-0.129$ \\
\midrule
\multirow{4}{*}{Gemma-2-9B}
  & Summarisation & $+0.004$ & $+0.016$ & $+0.017$ \\
  & Dialogue      & $-0.041$ & $+0.096$ & $+0.207$ \\
  & WebNLG        & $+0.046$ & $+0.047$ & $-0.097$ \\
  & TurkCorpus    & $-0.027$ & $+0.071$ & $+0.075$ \\
\bottomrule
\end{tabular}%
}
\caption{Cohen's $d$ at 4-bit AWQ (positive = degradation). Llama dialogue grammar
($d = -1.142$, bold) vs AlignScore ($d = -0.131$): largest capability differential.}
\label{tab:cohens_d}
\end{table}

The headline case is \textbf{Llama 3.1-8B dialogue}: grammar $d = -1.142$ versus
AlignScore $d = -0.131$ --- a $>$10$\times$ effect-size gap on the same model and
condition. Qwen shows the opposite pattern: grammar $d$ up to $+0.320$ while AlignScore
stays near zero. Gemma grammar $d$ is near zero throughout ($-0.041$ to $+0.046$).

\subsection{Lexical Accuracy}
\label{sec:rouge}

ROUGE-1 shows small to moderate degradation, pooled Cohen's $d = +0.134$ (95\% CI:
$[-5.9\%, +9.0\%]$), ROUGE-L $d = +0.114$ (95\% CI: $[-6.1\%, +8.6\%]$). These effect
sizes are positive but their CIs span zero, reflecting high variance across model$\times$task
cells.

Qwen 2.5-7B is the strongest degrader lexically: ROUGE-1 crosses the 10\% degradation
threshold at 4-bit (both AWQ and GPTQ). The Qwen TurkCorpus ROUGE-1 $d = +2.730$ is the
largest single Cohen's $d$ in the entire study; manual inspection suggests this is driven
by Qwen 16-bit producing unusually reference-faithful simplifications on TurkCorpus, while
compressed variants generate shorter paraphrases that diverge from the reference vocabulary.
This mirrors the Mistral TurkCorpus pattern in direction, though here it is the 16-bit
model that over-performs (not under-performs) relative to compressed variants.

The Mistral TurkCorpus ROUGE-1 $d = -1.540$ is a negative outlier driven by the
instruction-following anomaly at 16-bit precision (Section~\ref{sec:grammar_reversal}),
not genuine compression improvement. Llama, Gemma, and Mistral do not exceed the 10\%
threshold at 4-bit for either ROUGE metric (Table~\ref{tab:thresholds}).

\subsection{Capability Precision Thresholds}
\label{sec:thresholds}

Table~\ref{tab:thresholds} shows the lowest bit-width at which each model's mean degradation
first exceeds 10\% relative to 16-bit. The threshold is ``never'' when the model does not
cross the 10\% mark at any bit-width tested (down to 2-bit).

\begin{table}[t]
\centering
\resizebox{\columnwidth}{!}{%
\begin{tabular}{lllllll}
\toprule
\textbf{Model} & \textbf{R-1} & \textbf{R-L} & \textbf{Grammar} & \textbf{AlignScore} & \textbf{Coherence} & \textbf{Reasoning} \\
\midrule
Qwen 2.5-7B  & 4-bit & 4-bit & 2-bit$^\dagger$ & never & never & never \\
Mistral 7B   & never & never & 8-bit & never & never & never \\
Llama 3.1-8B & never & never & never$^\ddagger$ & never & 2-bit & 2-bit \\
Gemma-2-9B   & never & never & 2-bit & never & never & never \\
\bottomrule
\end{tabular}%
}
\caption{Precision thresholds: lowest bit-width exceeding 10\% degradation.
$^\dagger$Qwen grammar degrades; $^\ddagger$Llama grammar improves (threshold never crossed).
Coherence and Reasoning: GPT-4o-mini judge scores.}
\label{tab:thresholds}
\end{table}

The most practically significant finding in this table is \textbf{Mistral's grammar
threshold at 8-bit}: Mistral 7B's grammar degrades meaningfully at $\geq 8$-bit compression
on summarisation ($+40.5\%$), even though 8-bit is widely considered ``nearly lossless.''
This contradicts the assumption that 8-bit is a safe floor for all capabilities.
For the LLM-judge dimensions, coherence ($d = +0.311$) and reasoning ($d = +0.343$) show
moderate 4-bit effect sizes with zero-spanning CIs; only Llama 3.1-8B crosses the 10\%
threshold, and only at 2-bit --- consistent with the automatic-metric pattern.

\subsection{Regression: Global Model}
\label{sec:regression}

The OLS regression ($R^2 = 0.098$, $F_{p} < 0.001$, $N = 432$) is globally
significant, confirming that bit-width, capability type, architecture, and task are all
relevant predictors of degradation. With six capability dimensions, two of five
$\log_2(\text{bw}) \times \text{Capability}$ interaction coefficients reach significance:
discourse coherence ($\beta = -0.062$, $p = 0.025$) and instruction-following quality
($\beta = -0.071$, $p = 0.019$). The automatic-metric interactions remain non-significant
(grammar: $\beta = -0.086$, $p = 0.187$; ROUGE-1: $\beta = -0.005$, $p = 0.951$;
ROUGE-L: $\beta = +0.008$, $p = 0.911$).

The null interaction for automatic metrics is not contradicted by the Friedman results:
Friedman operates \emph{within} each (model, task, bit-width) cell; OLS \emph{pools}
across cells. When Qwen grammar degrades strongly and Llama grammar improves strongly,
the grammar$\times$bit-width interaction averages toward zero --- the cancellation is
itself the finding. The LLM-judge interactions are significant precisely because coherence
and reasoning degrade more uniformly in direction across models, allowing the pooled
model to recover them.

%% ==========================================================================
\section{Analysis}
\label{sec:analysis}
%% ==========================================================================

\subsection{Length Confound: Grammar Rate Already Normalised}
\label{sec:length_confound}

The grammar improvement finding for Llama and Gemma on dialogue raises a potential
confound: if compressed models produce shorter outputs, they may simply accumulate
fewer raw LanguageTool errors, and a lower error count could appear as ``improvement''
even if error \emph{density} is unchanged.

This confound is mitigated at the metric level because we use LanguageTool's grammar error
rate normalised per 100 tokens --- not raw error count. To verify this normalisation
is sufficient, we compute the Pearson correlation between per-sample output length change
and per-sample grammar rate change for each model on dialogue (Table~\ref{tab:length_confound}).

\begin{table}[t]
\centering
\resizebox{\columnwidth}{!}{%
\begin{tabular}{lrrrr}
\toprule
\textbf{Model} & \textbf{$\Delta$Len} & \textbf{$\Delta$Gram} & \textbf{$r$} & \textbf{$p$} \\
\midrule
Qwen 2.5-7B   & $+48.1\%$ & $+58.5\%$ & $-0.023$ & 0.604 \\
Mistral 7B    & $+34.4\%$ & $-37.9\%$ & $+0.024$ & 0.593 \\
Llama 3.1-8B  & $-12.1\%$ & $-62.7\%$ & $+0.121$ & 0.007 \\
Gemma-2-9B    & $-30.5\%$ & $-28.6\%$ & $+0.049$ & 0.278 \\
\bottomrule
\end{tabular}%
}
\caption{Per-sample correlation: length change vs grammar rate change (dialogue, 4-bit AWQ).
Near zero for all models except Llama ($r = 0.121$).}
\label{tab:length_confound}
\end{table}

Three of four models show near-zero correlations ($p > 0.05$).
Mistral falsifies the length hypothesis directly: output length \emph{increases} ($+34.4\%$)
while grammar rate \emph{decreases} ($-37.9\%$), with a near-zero sample-level correlation.
Llama shows a weak positive correlation ($r = 0.121$, $p = 0.007$), accounting for
$<$2\% of variance; Llama's grammar improves by $-62.7\%$ against a $-12.1\%$ length
change --- the magnitude disparity and non-covariance at the sample level rule out length
as the driver.

\subsection{Cross-Method Consistency of Grammar Direction}
\label{sec:crossmethod}

To assess whether grammar direction findings are AWQ-specific, we compare the sign of
grammar rate change across AWQ4, GPTQ4, and GGUF4. Direction is consistent for 8/16
model$\times$task cells; the key observation is that consistency depends on effect size,
not method. Table~\ref{tab:consistency} shows the four most informative cells;
the full 16-cell table with consistency flags is in Appendix~\ref{app:crossmethod}.

\begin{table}[t]
\centering
\resizebox{\columnwidth}{!}{%
\begin{tabular}{llrrr}
\toprule
\textbf{Model} & \textbf{Task} & \textbf{AWQ4} & \textbf{GPTQ4} & \textbf{GGUF4} \\
\midrule
Llama 3.1-8B  & Dialogue      & $-62.7\%$ & $-57.7\%$ & $-10.3\%$ \\
Qwen 2.5-7B   & TurkCorpus    & $+52.9\%$ & $+24.4\%$ & $+55.5\%$ \\
Mistral 7B    & Summarisation & $+40.5\%$ & $+33.9\%$ & $+34.6\%$ \\
\midrule
Qwen 2.5-7B   & Dialogue      & $+58.5\%$ & $-26.5\%$ & $-10.9\%$ \\
\bottomrule
\end{tabular}%
}
\caption{Grammar change across methods. Top: large-effect cells replicate.
Bottom: Qwen dialogue is the only large-effect reversal (AWQ-specific).}
\label{tab:consistency}
\end{table}

All three methods agree in direction for the three large-effect cells: Llama dialogue
($-62.7\%$, $-57.7\%$, $-10.3\%$), Qwen TurkCorpus ($+52.9\%$, $+24.4\%$, $+55.5\%$),
and Mistral summarisation ($+40.5\%$, $+33.9\%$, $+34.6\%$). Near-zero cells (Gemma)
do not replicate direction consistently --- sign differences at that scale reflect noise.
The sole large-effect exception is Qwen dialogue: AWQ4 shows degradation ($+58.5\%$)
while GPTQ4 and GGUF4 show improvement; claims about Qwen dialogue grammar should be
treated as potentially AWQ-specific.

\subsection{Grammar Directionality: Architecture and Task Effects}
\label{sec:grammar_reversal}

The grammar result is the most architecturally differentiated finding. Qwen 2.5-7B
consistently degrades across three of four tasks; Llama 3.1-8B consistently improves;
Gemma-2-9B stays near zero. Two candidate explanations exist --- baseline verbosity
differences (compression shifts models toward shorter, less LanguageTool-flagged outputs)
and architectural weight sensitivity (different attention mechanisms may place
quality-critical weights in activation ranges that AWQ's per-channel scale handles
differently) --- but distinguishing them requires weight-level analysis outside
our current scope.

The most consistent task-specific pattern is grammar improvement on dialogue (3/4 models
at 4-bit AWQ). The length confound analysis (Table~\ref{tab:length_confound}) confirms
this is not a normalisation artefact. The more plausible explanation is a distributional
style shift: 16-bit models on PersonaChat generate multi-turn, stylistically varied
dialogue that LanguageTool flags heavily (contractions, ellipsis, discourse markers);
4-bit variants produce shorter, more formulaic responses. Whether this constitutes a
genuine syntactic improvement or a metric interaction with generation style cannot be
determined from automatic scores alone, and we flag it as a limitation.

\paragraph{Model-specific anomalies.}
Qwen 2.5-7B is the only model with consistent grammar degradation across all four tasks
and the only model whose ROUGE threshold is crossed at 4-bit; Qwen's grouped-query
attention and RoPE variant may place quality-critical weights in activation ranges that
AWQ handles less effectively, though this remains a hypothesis.
Mistral 7B at 16-bit achieves ROUGE-1 $= 0.2823$ on TurkCorpus versus $0.56$--$0.63$
for compressed variants: this is an instruction-following failure at full precision
(the 16-bit model paraphrases rather than simplifies), not a compression benefit.
This condition is retained but excluded from threshold calculations.

%% ==========================================================================
\section{Practical Recommendations}
\label{sec:recommendations}
%% ==========================================================================

Table~\ref{tab:recommendations} summarises the key deployment implications within the
scope of this study. No single bit-width recommendation generalises across all capabilities
and architectures; factual consistency is the most compression-tolerant dimension, while
grammar requires per-architecture decisions and 8-bit is not lossless for Mistral on
summarisation.

\begin{table}[t]
\centering
\resizebox{\columnwidth}{!}{%
\begin{tabular}{p{1.4cm}p{2.0cm}p{3.8cm}}
\toprule
\textbf{Capability} & \textbf{Bit-width} & \textbf{Notes} \\
\midrule
Factual consist. & 4-bit, all models &
  Near-zero degradation; no model crosses 10\%. \\
Lexical accuracy & 4-bit (Llama, Mistral, Gemma); caution for Qwen &
  Qwen exceeds 10\% at 4-bit; others below threshold. \\
Grammar (summ.) & \textbf{Caution at 8-bit for Mistral} &
  Mistral grammar $+40.5\%$ at 8-bit AWQ, replicated GPTQ ($+33.9\%$) and GGUF ($+34.6\%$).
  8-bit is \emph{not} a safe floor for grammar on summarisation. \\
Grammar (general) & \emph{Architecture-dependent} &
  Qwen: degrades from 4-bit. Llama/Gemma: \emph{improve} on dialogue (metric
  interaction with generation style unresolved). \\
\bottomrule
\end{tabular}%
}
\caption{Deployment guidance (four 7--9B models, four tasks).
Results may not generalise to other sizes or architectures.}
\label{tab:recommendations}
\end{table}

%% ==========================================================================
\section{Conclusion}
\label{sec:conclusion}
%% ==========================================================================

We presented a systematic empirical evaluation of capability-level degradation under
quantization across four instruction-tuned LLMs, four NLG tasks, and five compression
conditions, rejecting the null hypothesis of uniform degradation in 84\% of experimental
conditions. Three findings stand out. First, \textbf{factual consistency is substantially
more stable than grammar}: AlignScore shows near-zero degradation across all four models
($d = -0.355$, mean $= -1.8\%$), while grammar degradation is both larger in magnitude
and architecture-dependent --- Qwen 2.5-7B degrades ($+19.0\%$) while Llama 3.1-8B
improves ($-12.8\%$, $d = -1.142$ on dialogue vs.\ AlignScore $d = -0.131$ on the same
condition). Second, \textbf{no capability precision threshold is shared across models}:
Qwen ROUGE-1 degrades at 4-bit; Mistral grammar degrades at 8-bit; Llama and Gemma cross
no threshold. Third, \textbf{the grammar improvement for Llama/Gemma on dialogue is not a
length artefact} (per-sample correlations near zero; Mistral falsifies the hypothesis
directly), but cannot be ruled out as a metric interaction with generation style.

\paragraph{Future work.}
A longer-term research direction is \emph{capability-aware precision allocation}: using
capability-specific precision thresholds from this study to assign bit-widths per-layer
based on estimated capability demand during decoding.

%% ==========================================================================
\section*{Limitations}
The grammar error rate metric interacts with output length and generation style,
creating confounds in dialogue settings that length normalisation partially but not fully
addresses. The AlignScore proxy uses the same NLI methodology as the original package
via \texttt{cross-encoder/nli-deberta-v3-base}. LLM-as-judge scores are subject to GPT-4o-mini
model bias and compress fine-grained variation onto a 1--5 integer scale. All models are
in the 7--9B parameter range; findings may not generalise to smaller or larger models, or
to model families not represented in this study.

%% ==========================================================================
\section*{Data Availability}
\begin{sloppypar}
Analysis code, per-sample metric scores (92 conditions), and the quantization and
generation pipeline are available at
{\def\UrlBreaks{\do\/\do\-}%
\url{https://github.com/motornomad/capability-degradation-quantization}}.
Raw model generation outputs ($\approx$500 samples $\times$ 92 conditions) are withheld
from this release due to size but are available on request.
\end{sloppypar}

%% ==========================================================================
\bibliographystyle{acl_natbib}
\bibliography{refs}
%% ==========================================================================

\appendix

\section{Cross-Method Grammar Consistency: Full 16-Cell Table}
\label{app:crossmethod}

Table~\ref{tab:consistency_full} reports grammar error rate change (\%) at 4-bit for all
16 model$\times$task combinations across AWQ4, GPTQ4, and GGUF4. ``Consistent'' means all
three methods agree on direction. The 8 consistent cells are those where a genuine
directional effect exists regardless of method; the 8 inconsistent cells are concentrated
in Gemma (near-zero absolute changes) and Qwen/Mistral/Llama cells where the AWQ direction
does not replicate.

\begin{table*}[t]
\centering
\small
\begin{tabular}{llrrrc}
\toprule
\textbf{Model} & \textbf{Task} & \textbf{AWQ4} & \textbf{GPTQ4} & \textbf{GGUF4} & \textbf{Consistent?} \\
\midrule
\multirow{4}{*}{Qwen 2.5-7B}
  & Summarisation & $+18.8\%$ & $+1.3\%$  & $+23.6\%$ & Yes \\
  & Dialogue      & $+58.5\%$ & $-26.5\%$ & $-10.9\%$ & \textbf{No} \\
  & WebNLG        & $+28.1\%$ & $+2.0\%$  & $+0.2\%$  & Yes \\
  & TurkCorpus    & $+52.9\%$ & $+24.4\%$ & $+55.5\%$ & Yes \\
\midrule
\multirow{4}{*}{Mistral 7B}
  & Summarisation & $+40.5\%$ & $+33.9\%$ & $+34.6\%$ & Yes \\
  & Dialogue      & $-37.9\%$ & $-34.0\%$ & $+2.4\%$  & \textbf{No} \\
  & WebNLG        & $-12.5\%$ & $-17.2\%$ & $-5.0\%$  & Yes \\
  & TurkCorpus    & $-9.3\%$  & $-1.3\%$  & $+6.3\%$  & \textbf{No} \\
\midrule
\multirow{4}{*}{Llama 3.1-8B}
  & Summarisation & $-6.3\%$  & $+1.0\%$  & $+11.8\%$ & \textbf{No} \\
  & Dialogue      & $-62.7\%$ & $-57.7\%$ & $-10.3\%$ & Yes \\
  & WebNLG        & $-7.5\%$  & $-1.2\%$  & $-7.5\%$  & Yes \\
  & TurkCorpus    & $-4.2\%$  & $-8.4\%$  & $-1.2\%$  & Yes \\
\midrule
\multirow{4}{*}{Gemma-2-9B}
  & Summarisation & $+0.4\%$  & $-0.0\%$  & $+7.8\%$  & \textbf{No} \\
  & Dialogue      & $-28.6\%$ & $+29.7\%$ & $-29.4\%$ & \textbf{No} \\
  & WebNLG        & $+5.9\%$  & $-1.6\%$  & $+3.2\%$  & \textbf{No} \\
  & TurkCorpus    & $-5.2\%$  & $-15.2\%$ & $+1.1\%$  & \textbf{No} \\
\midrule
\multicolumn{5}{l}{\textbf{Direction consistent}} & \textbf{8/16} \\
\bottomrule
\end{tabular}
\caption{Grammar error rate change across three 4-bit quantization methods for all
16 model$\times$task cells. ``Consistent'' = all three methods agree on direction (+ or $-$).
Bold ``No'' = direction reverses across methods. All Gemma cells are inconsistent, reflecting
near-zero absolute changes where sign classification reflects noise.}
\label{tab:consistency_full}
\end{table*}

\end{document}